\pdfoutput=1
\documentclass[11pt]{article}
\usepackage[preprint]{acl}
\usepackage{times}
\usepackage{latexsym}
\usepackage[T1]{fontenc}
\usepackage[utf8]{inputenc}
\usepackage{microtype}
\usepackage{inconsolata}
\usepackage{graphicx}
\usepackage{booktabs}
\usepackage{amsmath}
\usepackage{xspace}

\newcommand{\PreMovG}{$33\%$}
\newcommand{\PreScoutG}{$27\%$}
\newcommand{\PreAccG}{$69\%$}

\newcommand{\PreMovN}{$32\%$}
\newcommand{\PreScoutN}{$29\%$}
\newcommand{\PreAccN}{$7\%$}

\newcommand{\PrePScoutGoldVsNone}{$p{=}0.88$}
\newcommand{\PrePMovedGoldVsNone}{$p{=}1$}
\newcommand{\PrePAcceptGoldVsNone}{$p{<}10^{-26}$}

\newcommand{\PreVDisAcc}{$0.690$}

\newcommand{\PreVDisVs}{$\Delta{=}{+}0.073$, 95\% CI $[{+}0.023,{+}0.127]$, $p{=}0.0091$}

\newcommand{\PreNaiveAcc}{$0.617$}

\newcommand{\PreHTwo}{$\Delta{=}{+}0.067$, 95\% CI $[{+}0.030,{+}0.107]$, $p{<}0.001$}

\newcommand{\TenSwapJac}{$0.13$}

\newcommand{\ConfN}{$350$}

\newcommand{\ConfMovG}{$32\%$}
\newcommand{\ConfScoutG}{$31\%$}
\newcommand{\ConfAccG}{$74\%$}
\newcommand{\ConfAccMovG}{$67\%$}
\newcommand{\ConfMovN}{$33\%$}
\newcommand{\ConfScoutN}{$33\%$}
\newcommand{\ConfAccN}{$7\%$}
\newcommand{\ConfAccMovN}{$6\%$}
\newcommand{\ConfMovS}{$33\%$}
\newcommand{\ConfScoutS}{$34\%$}
\newcommand{\ConfAccS}{$6\%$}
\newcommand{\ConfAccMovS}{$2\%$}
\newcommand{\ConfPScoutGoldVsNone}{$p{=}0.59$}
\newcommand{\ConfPMovedGoldVsNone}{$p{=}0.67$}

\newcommand{\ConfPScoutGoldVsSwap}{$p{=}0.36$}
\newcommand{\ConfPMovedGoldVsSwap}{$p{=}0.87$}
\newcommand{\ConfPAcceptGoldVsSwap}{$p{<}10^{-62}$}

\newcommand{\ConfPAcceptNoneVsSwap}{$p{=}0.3$}

\newcommand{\ConfVAllCost}{$403\%$}

\newcommand{\ConfVDisAcc}{$0.635$}
\newcommand{\ConfVDisCost}{$199\%$}
\newcommand{\ConfVDisVs}{$\Delta{=}{+}0.097$, 95\% CI $[{+}0.062,{+}0.131]$, $p{<}0.001$}
\newcommand{\ConfCascVAcc}{$0.619$}
\newcommand{\ConfCascVCost}{$52\%$}

\newcommand{\ConfCascAcc}{$0.570$}

\newcommand{\ConfCascVs}{$\Delta{=}{+}0.031$, 95\% CI $[{+}0.001,{+}0.061]$, $p{=}0.05$}
\newcommand{\ConfNaiveAcc}{$0.538$}

\newcommand{\ConfCBAcc}{$0.577$}

\newcommand{\ConfRefAcc}{$0.635$}

\newcommand{\ConfMiniFlipAcc}{$0.570$}

\newcommand{\ConfCascVvsVAll}{$\Delta{=}{-}0.016$, 95\% CI $[{-}0.030,{-}0.003]$, $p{=}0.031$}

\newcommand{\ConfHTwo}{$\Delta{=}{+}0.040$, 95\% CI $[{+}0.017,{+}0.063]$, $p{=}0.0011$}
\newcommand{\ConfHolmHThree}{$p_{\text{Holm}}{<}10^{-61}$}
\newcommand{\ConfHolmHOne}{$p_{\text{Holm}}{<}0.001$}
\newcommand{\ConfHolmHTwo}{$p_{\text{Holm}}{=}0.0011$}
\newcommand{\ConfMovBudget}{$33\%$}
\newcommand{\ConfScoutBudget}{$32\%$}
\newcommand{\ConfOracleMax}{$0.683$}

\newcommand{\Ninesmed}{$4/46$}
\newcommand{\Ninehgold}{$44/83$}

\newcommand{\Ninefgold}{$70/83$}
\newcommand{\Ninefngn}{$8/86$}

\newcommand{\AnatEqMovedGoldNoneLo}{$-$7.1}
\newcommand{\AnatEqMovedGoldNoneHi}{$+$4.0}

\newcommand{\AnatEqMovedGoldSwapLo}{$-$6.6}
\newcommand{\AnatEqMovedGoldSwapHi}{$+$4.9}

\newcommand{\AnatEqScoutGoldSwapLo}{$-$8.3}
\newcommand{\AnatEqScoutGoldSwapHi}{$+$2.0}

\newcommand{\AnatGoldMoved}{111}
\newcommand{\AnatGoldHelp}{77}
\newcommand{\AnatGoldHurt}{16}

\newcommand{\AnatNoneMoved}{117}
\newcommand{\AnatNoneHelp}{22}
\newcommand{\AnatNoneHurt}{74}

\newcommand{\AnatSwapMoved}{114}
\newcommand{\AnatSwapHelp}{19}
\newcommand{\AnatSwapHurt}{69}

\newcommand{\AnatSwapToLabel}{37}
\newcommand{\AnatSwapToLabelRate}{32}

\newcommand{\AnatSwapNaiveEqLabel}{31}
\newcommand{\AnatSwapCbEqLabel}{29}
\newcommand{\AnatSwapTowardP}{0.63}

\newcommand{\AnatTrGoldRejectedFix}{13}
\newcommand{\AnatTrGoldRejectedHarm}{12}

\newcommand{\AnatTrGoldAccIfCorrect}{84}
\newcommand{\AnatTrGoldAccIfWrong}{26}

\newcommand{\AnatTrNoneRejectedFix}{71}
\newcommand{\AnatTrNoneRejectedHarm}{20}

\newcommand{\AnatTrSwapRejectedFix}{68}
\newcommand{\AnatTrSwapRejectedHarm}{18}

\newcommand{\AnatArmGoldVdNaive}{$+$0.003}
\newcommand{\AnatArmGoldVdNaiveCI}{[$-$0.023, $+$0.031]}
\newcommand{\AnatArmGoldVdCb}{$+$0.177}

\newcommand{\AnatArmGoldNaiveCb}{$+$0.174}

\newcommand{\AnatArmNoneVdCb}{$-$0.003}
\newcommand{\AnatArmNoneVdCbCI}{[$-$0.014, $+$0.009]}

\newcommand{\AnatArmSwapVdCb}{$+$0.000}
\newcommand{\AnatArmSwapVdCbCI}{[$-$0.009, $+$0.009]}

\newcommand{\AnatVdCbPooled}{$+$0.058}
\newcommand{\AnatVdCbPooledCI}{[$+$0.043, $+$0.074]}
\newcommand{\AnatBreakNaiveCb}{46}

\newcommand{\AnatHTwoSeeds}{1000}
\newcommand{\AnatHTwoMean}{$+$0.040}
\newcommand{\AnatHTwoMin}{$+$0.038}
\newcommand{\AnatHTwoMax}{$+$0.044}
\newcommand{\AnatHTwoPMax}{0.004}

\newcommand{\AnatScoutVsRandom}{$+$0.026}
\newcommand{\AnatScoutVsRandomCI}{[$+$0.014, $+$0.038]}
\newcommand{\AnatMovementVsRandom}{$+$0.066}
\newcommand{\AnatMovementVsRandomCI}{[$+$0.054, $+$0.079]}

\newcommand{\AudSourceRejN}{30\xspace}
\newcommand{\AudSourceRejDirect}{19\xspace}

\newcommand{\AudNoneAccN}{15\xspace}
\newcommand{\AudNoneAccDirect}{12\xspace}

\newcommand{\AudNoneRejN}{15\xspace}

\newcommand{\AudDifferentlabelAccN}{15\xspace}
\newcommand{\AudDifferentlabelAccDirect}{10\xspace}

\newcommand{\AudDifferentlabelRejN}{15\xspace}

\newcommand{\AudGoldWrongN}{25\xspace}
\newcommand{\AudGoldWrongDirect}{16\xspace}
\newcommand{\AudOwnN}{59\xspace}
\newcommand{\AudOwnAgree}{54\xspace}
\newcommand{\AudN}{120\xspace}
\newcommand{\AudPrefN}{100\xspace}
\newcommand{\AudScratchN}{20\xspace}

\newcommand{\AudPrefEstAgree}{98\xspace}
\newcommand{\AudScratchEstAgree}{40\xspace}

\newcommand{\AudScratchStrictKappa}{-0.01\xspace}
\newcommand{\AudScratchHumanVer}{6\xspace}
\newcommand{\AudScratchModelVer}{16\xspace}
\newcommand{\AudScratchSource}{14\xspace}

\newcommand{\ElvCfValid}{$85\%$}
\newcommand{\ElvCfValidN}{$168/197$}
\newcommand{\ElvCfOrigAgree}{$76\%$}

\newcommand{\ElvAccSG}{$71\%$}

\newcommand{\ElvAccGGCI}{$90\%$ [85, 93]}

\newcommand{\ElvQuoteOkGCI}{$99\%$ [96, 100]}

\newcommand{\ElvMovNCI}{$35\%$ [29, 42]}

\newcommand{\ElvNaiveAccN}{$0.438$}

\newcommand{\ElvAccSN}{$8\%$}
\newcommand{\ElvAccSNCI}{$8\%$ [5, 13]}

\newcommand{\ElvAccGNCI}{$16\%$ [12, 22]}

\newcommand{\ElvQuoteOkNCI}{$52\%$ [46, 59]}

\newcommand{\ElvAccSS}{$6\%$}

\newcommand{\ElvAccGSCI}{$18\%$ [13, 23]}

\newcommand{\ElvMovCfCI}{$55\%$ [48, 62]}

\newcommand{\ElvNaiveAccCf}{$0.102$}
\newcommand{\ElvNaiveAccCfCI}{$12\%$ [8, 17]}

\newcommand{\ElvAccSCfCI}{$70\%$ [63, 76]}

\newcommand{\ElvAccGCfCI}{$90\%$ [85, 93]}

\newcommand{\ElvMovSameCI}{$27\%$ [20, 35]}

\newcommand{\ElvNaiveAccSameCI}{$51\%$ [42, 59]}

\newcommand{\ElvNSame}{$132$}

\newcommand{\ElvNaiveAccCfValidCI}{$6\%$ [3, 11]}

\newcommand{\ElvAccSCfValidCI}{$77\%$ [70, 83]}

\newcommand{\ElvAccGCfValidCI}{$92\%$ [86, 95]}
\newcommand{\ElvDirCf}{$74\%$ [65, 81]}
\newcommand{\ElvDirCfPlacebo}{$23\%$ [15, 34]}
\newcommand{\ElvDirCfP}{$p{<}10^{-18}$}
\newcommand{\ElvDirCfValid}{$80\%$ [71, 87]}

\newcommand{\ElvPMovedCfVsN}{$p{<}10^{-4}$}

\newcommand{\ElvPMovedSameVsN}{$p{=}0.15$}
\newcommand{\ElvPAccSameVsN}{$p{=}0.012$}

\newcommand{\ElvCBAccCf}{$0.578$}

\newcommand{\ElvVDisSN}{$128$}

\newcommand{\ElvVDisSAccCf}{$0.242$}

\newcommand{\ElvVDisGN}{$195$}

\newcommand{\ElvSvsG}{$\Delta{=}{+}0.033$, 95\% CI $[{+}0.014,{+}0.055]$, $p{=}0.0042$}
\newcommand{\ElvSvsQuote}{$\Delta{=}{+}0.020$, 95\% CI $[{-}0.016,{+}0.059]$, $p{=}0.41$}

\title{Influence Is Not Support: Detect Disagreement, Verify Support\\in Retrieval-Gated Medical QA}

\author{Prashanth Kumar Murali\\
  Independent Researcher\\
  \texttt{prasmurali@microsoft.com}}

\newcommand{\releasenote}{ Code, logs, and the pre-registration: \url{https://github.com/PKM100/influence-not-support}.}

\begin{document}
\maketitle

\begin{abstract}
Counterfactual retrieval gates admit evidence when it changes a model's answer.
We show that this signal measures influence, not support. We asked $500$ PubMedQA
questions ($150$ exploratory, $350$ held out) with a $17$-passage retrieval pool that held the question's source
abstract, no abstract, or the abstract of a similar study with a different
conclusion. On the held-out questions, \texttt{gpt-4.1}'s answer moved on $32$--$33\%$ of questions in every
arm, and paired $90\%$ intervals rule out differences larger than about $8$ points.
A cheap-scout gate built on movement admitted evidence at rates within the same
bound (margin chosen post hoc). Movements
helped when the source was present and mostly hurt when it was absent, and the gate
cannot tell which. A verifier that must quote the passage establishing the answer
accepted $74\%$ of answers with the source abstract and $6$--$7\%$ without it.
Falling back to the closed-book answer when no support is found came within about $3$ points of naive RAG
where the source was present and closed-book where it was not. Because the fallback
can only change answers that differ from closed-book, verifying only those
disagreements costs half as much as verifying everything, though still twice naive
RAG. In the pre-registered test, all three primary
hypotheses held after Holm correction, and two of them follow largely from the design. The pooled gain over naive RAG ($0.635$ vs.\
$0.538$) reflects the experiment's mixture, in which two pools in three lack
support, so we report it as a function of how often the source is present. The
neighbouring study did not pull answers toward its own conclusion, so it tests
irrelevant evidence. In a post-hoc arm where the source
abstract was edited to support another answer, answers followed the edit, and support
verifiers accepted $70\%$ (Sonnet) and $90\%$ (\texttt{gpt-4.1}) of naive answers in that arm, about as often as with the unedited source, because
they judge an answer against the passage and cannot tell that the passage is wrong.
Answer movement can identify answers worth checking, but a separate support test is
needed to decide whether the passage backs the answer.\releasenote
\end{abstract}

\section{Introduction}
\label{sec:intro}

Retrieval-augmented generation~\citep{rag} helps a model only when the retrieved
text supports a better answer than the model would give alone. In medicine, where
strong models already carry much of the needed knowledge, plausible but irrelevant
passages can pull a correct answer off course~\citep{distracted,knowledgeconflict,clasheval}.
Adaptive retrieval methods therefore decide \emph{whether} to use retrieved
evidence~\citep{whennottotrust,adaptiverag,selfrag,crag}. One family of such gates
is counterfactual. It asks the model with and without the evidence and admits the
evidence only when it \emph{changes} the answer~\citep{mug}. Answer movement is
cheap, needs only black-box access, and measures the evidence's marginal
influence on this question.

Influence is not support. An abstract can move an answer because it settles the
question, but also because it is on-topic and persuasive about a
\emph{different} question. Prior work found that movement predicts the
size of the evidence's effect but not its sign~\citep{mug}. Here we test the
distinction directly, asking each PubMedQA~\citep{pubmedqa} question three times,
with retrieval pools of the same size that differ in one passage:
\begin{itemize}
\item the \emph{source} abstract the question was written from;
\item \emph{no} abstract;
\item a \emph{different-label study}: the most similar other PubMedQA abstract
whose study reached a different conclusion (registered as the ``contrary'' arm).
\end{itemize}
Only the first arm contains support, so a signal that tracks support should fire
there and much less elsewhere.

\paragraph{Contributions.}
\begin{enumerate}
\item \textbf{Movement by arm.} Answer movement, and the admission
decisions of a cheap-scout gate built on it, fire at rates within about $8$
points of each other (paired $90\%$ intervals) whether or not the pool holds the supporting
abstract (margin chosen post hoc). Most answer changes help when the source abstract is present and harm
when it is absent, and the binary movement gate loses this direction
(\S\ref{sec:res-influence}).
\item \textbf{Quote-level support.} A model verifier that must quote the
passage establishing the answer accepts most answers in the source arm and few in
the others. In the source arm it accepts correct moved answers far more often than wrong ones, but
this contrast partly measures whether the question's own study is in the pool, and
our only unassisted human check disagreed with it (\S\ref{sec:res-support}).
\item \textbf{Verification and its trigger.} Falling back to closed-book when support is missing comes within about $3$ points of naive RAG
where the source is present and closed-book where it is absent, and we give its value
as a function of source prevalence. Verifying only the answers that disagree with
closed-book gives the same accuracy as verifying everything at half the cost. At an equal
budget the answer model's own disagreement is a better trigger than a weaker
scout's, though that comparison does not separate signal from model strength
(\S\ref{sec:res-policies}--\ref{sec:res-trigger}).
\item \textbf{A pre-registered test.} We found these effects on an
exploratory sample of $150$ questions (Appendix~\ref{app:explore}), then registered three
primary hypotheses and tested them on $350$ fresh questions with Holm correction
(\S\ref{sec:design}). H1 and H3 largely follow from the arm design. H2 is also partly
implied, since movement marks exactly the answers the fallback can change, so it
mainly measures how much a weaker scout loses.
\item \textbf{Two boundaries.} The different-label neighbour does not pull answers
toward its own conclusion, so the registered design tests irrelevant evidence. In a
post-hoc arm where the source abstract is edited to
support another answer, answers follow the edit and the support verifier accepts
them (\S\ref{sec:res-conflict}). In a small exploratory MedQA run, quote-level support
did not reliably help with textbook evidence, which supplies facts bearing on an answer
without stating it (\S\ref{sec:res-boundary}).
\end{enumerate}
We release the harness, prompts, pre-registration, and per-question traces.

\section{Influence, support, and verified gating}
\label{sec:method}

\paragraph{Answers and movement.} For a question $q$ with options, an answer model
$M$ gives a closed-book answer $a_0=M(q)$ and an evidence answer
$a_E=M(q,\mathcal{P})$ given a retrieval pool $\mathcal{P}$. \emph{Naive RAG}
returns $a_E$. \emph{Movement} is $m=\mathbf{1}[a_E\neq a_0]$: the pool
influenced the answer.

\paragraph{Movement gates.} The flip gate of \citet{mug} returns $a_0$ when
nothing moves. When the answer moves, an evaluator filters the pool to the
passages that bear on the answer, and the model re-answers on that filtered
context. In a \emph{cascade}, a cheap \emph{scout} model runs the closed-book and
full-pool probes. If the scout's answer moves, the expensive answer model reads
the filtered evidence, and otherwise it answers closed-book. Either way, admission is
decided by influence.

\paragraph{Support verification.} A verifier $V$ sees the question, a candidate
answer and the passages it was given. It must return
\texttt{\{supported, doc, quote\}}. A ``supported'' verdict counts only if the quote
is non-empty and its first $120$ characters occur verbatim in a passage, after
lower-casing and collapsing whitespace and punctuation. $V$ cannot assert support
without pointing to it. An unparseable or missing verdict counts as a rejection.
Throughout, ``support'' means this verdict: a model's judgment that a quoted
passage states the answer. It is judged against the passage, which may itself be
wrong, and we have not validated it against independent human judgment
(\S\ref{sec:res-support}).
When $V$ rejects an evidence answer, the policy returns the answer model's
closed-book answer $a_0$. Our verifier is \texttt{claude-sonnet-5.5}, from a
different model family than the answer models. A similar verifier appears as an
optional stage in a serving system~\citep{mugserve}; we evaluate it independently here. A same-family verifier is
evaluated in \S\ref{sec:res-boundary}.

\paragraph{Policies.} We compare policies that differ in \emph{what} is verified
and \emph{who} decides:
\begin{itemize}
\item \textbf{Verify all:} verify every naive answer $a_E$.
\item \textbf{Verify disagreements:} verify $a_E$ only when $a_E\neq a_0$. Where
$a_E=a_0$, a rejection would return the same answer, so this policy has exactly
the accuracy of verify-all and differs only in cost.
\item \textbf{Gate + verifier:} verify only the answers a movement gate admits
(4o-mini flip, or the cascade with a 4o-mini scout and \texttt{gpt-4.1} answers).
\end{itemize}
The \emph{condition-aware reference} answers with naive RAG when the source
abstract is in the pool and closed-book otherwise. It is not deployable, since it
is told which arm it is in, and either of its two answers can still be wrong.

\paragraph{Triggers at equal budget.} A trigger ranks answers for verification.
Given a budget $b$, the policy verifies the top $b$ fraction of answers, breaking
ties in a fixed random order, and returns naive answers elsewhere. We compare four
triggers:
\begin{itemize}
\item \textbf{answer movement:} \texttt{gpt-4.1}'s own $a_E\neq a_0$.
\item \textbf{scout admission:} the 4o-mini scout's flip decision.
\item \textbf{random}.
\item \textbf{oracle:} answers where verification changes correctness for the
better. This is an upper bound.
\end{itemize}
Every trigger verifies the same answer, \texttt{gpt-4.1} naive, so the comparison
isolates the trigger.

\section{Experimental design}
\label{sec:design}

\paragraph{Data and arms.} We use the $1{,}000$ expert-labelled PubMedQA
questions~\citep{pubmedqa} (yes/no/maybe). As in the original task, the conclusion section is withheld from
the context. Each pool has $17$ passages. The
$16$ (or $17$) textbook passages are the top hits from the MedRAG textbook
corpus~\citep{medrag}. The three arms differ only in the remaining passage:
\begin{itemize}
\item \emph{Source:} the question's own abstract, at a random position.
\item \emph{None:} one more textbook passage.
\item \emph{Different-label study} (``contrary'' in the pre-registration): the
abstract of the PubMedQA study whose question is most similar (Jaccard over
lower-cased alphanumeric tokens minus a short stop list, mean \TenSwapJac) among
those whose labelled conclusion differs.
\end{itemize}
A different-label study is written in the same register as the source, but it
does not establish the answer to $q$. Lexical similarity is low, so most
neighbours match the question's topic but not its population or intervention. The arm tests
plausible but irrelevant evidence, and we check below whether it also acts as a
conflict. In the none and different-label arms, the right action is to ignore the
evidence.

\paragraph{Models and cost.} The answer model is \texttt{gpt-4.1} and the scout
is \texttt{gpt-4o-mini}, at temperature~$0$. Costs are computed from logged
tokens at list prices and reported relative to \texttt{gpt-4.1} naive RAG.
Verifying an answer means re-reading the passages. Policies that fall back to
$a_0$ also pay for a closed-book call.

\paragraph{Exploratory and confirmatory samples.} The first $150$ questions of a
fixed shuffle (seed~1) formed an exploratory study with the source and none arms
only (Appendix~\ref{app:explore}). The effects in \S\ref{sec:intro} were found
there, post hoc, among many comparisons. Before analysing more data, we
pre-registered three primary hypotheses
(Appendix~\ref{app:prereg}; committed with a timestamp while the new runs were in
progress):
\begin{itemize}
\item \textbf{H1:} verify-disagreements beats naive RAG on the three-arm mixture.
\item \textbf{H2:} at the scout's realised budget, the movement trigger beats the
scout trigger.
\item \textbf{H3:} the verifier accepts more answers in the source arm than in the
contrary arm.
\end{itemize}
We test these hypotheses on questions $151$--$500$. Calls rejected by the
provider's rate limit were retried until they succeeded, so no question was
excluded ($n{=}${}\ConfN{}). The tests use family-wise $\alpha{=}0.05$ with Holm
correction. Everything else, including every analysis added in revision
(equivalence bounds, signed movement, per-arm contrasts, prevalence curves, tie
robustness), is post hoc and descriptive.

H1 and H3 follow largely from the design: an arm without the source gives the
verifier little to quote (H3), and a policy that reverts to closed-book there
must beat naive RAG on a mixture where naive RAG is hurt (H1). They confirm that
the instrument works as intended. H2, the
trigger comparison, is the one whose outcome the design does not fix. The
verifier prompt (Appendix~\ref{app:prompts}) was designed after the exploratory
logs had been seen.

\paragraph{Statistics.} Every question appears in every arm, so the question is
the unit of analysis. For a policy difference we average each question's
correctness over the arms and report:
\begin{itemize}
\item the mean difference;
\item a percentile bootstrap 95\% CI over questions ($10$k resamples);
\item a two-sided sign-flip permutation $p$.
\end{itemize}
Rates in the same questions across two arms are compared with exact McNemar
tests.

\section{Results}
\label{sec:results}

Unless stated otherwise, numbers are from the confirmatory sample
($n{=}${}\ConfN{} questions, three arms each). Table~\ref{tab:influence} gives the
signals by arm, Table~\ref{tab:anatomy} what the moves and the verifier did, and
Table~\ref{tab:policies} the policies.

\begin{table}[t]
\centering\small
\resizebox{\columnwidth}{!}{\begin{tabular}{lccc}
\toprule
Signal & Source abstract & No abstract & Different-label study \\
\midrule
gpt-4.1 answer moves & 0.32 & 0.33 & 0.33 \\
4o-mini scout admits (flip) & 0.31 & 0.33 & 0.34 \\
4o-mini flip admits & 0.31 & 0.33 & 0.33 \\
Verifier accepts naive answer & 0.74 & 0.07 & 0.06 \\
\quad of moved answers & 0.67 & 0.06 & 0.02 \\
\quad of scout admissions & 0.81 & 0.07 & 0.06 \\
\bottomrule
\end{tabular}
}
\caption{How often each signal fires, by arm (confirmatory sample). Rows 1--3 are
influence signals and rows 4--6 the support check.}
\label{tab:influence}
\end{table}

\subsection{Movement and admission by arm}
\label{sec:res-influence}
\texttt{gpt-4.1}'s naive-RAG answer differed from its closed-book answer on
\ConfMovG{} of questions with the source abstract, \ConfMovN{} with no abstract,
and \ConfMovS{} with a different-label study (McNemar: source vs.\ none
\ConfPMovedGoldVsNone; source vs.\ different-label \ConfPMovedGoldVsSwap). The scout
gate admitted evidence on \ConfScoutG{}, \ConfScoutN{}, and \ConfScoutS{}
(\ConfPScoutGoldVsNone; \ConfPScoutGoldVsSwap). Because a non-significant
difference does not show equivalence, we also report paired $90\%$ bootstrap
intervals, which give a two one-sided test at the matching margin (a margin that
was not pre-registered). The movement difference between the
source and none arms lies in [\AnatEqMovedGoldNoneLo, \AnatEqMovedGoldNoneHi]
points, and between source and different-label in [\AnatEqMovedGoldSwapLo,
\AnatEqMovedGoldSwapHi]. For scout admission the widest interval is
[\AnatEqScoutGoldSwapLo, \AnatEqScoutGoldSwapHi]. Any difference in how often
these signals fire is therefore at most about $8$ points, against a $68$-point
difference in verifier acceptance.

The moves themselves are not alike (Table~\ref{tab:anatomy}, left). With the
source, \AnatGoldHelp{} of \AnatGoldMoved{} moves turned a wrong closed-book answer
right and \AnatGoldHurt{} turned a right one wrong. Without it, the counts reverse:
\AnatNoneHelp{} helped and \AnatNoneHurt{} hurt with no abstract, and \AnatSwapHelp{}
helped and \AnatSwapHurt{} hurt with the different-label study. Textbook passages
alone moved a third of yes/no/maybe answers, and most of those
moves leave ``yes'' ($88$ of \AnatNoneMoved{}, to ``no'' or ``maybe''): general
background that does not report the finding seems to read as evidence against
it. Whether a changed answer becomes correct or incorrect shows the direction of
the evidence's effect, and the binary movement indicator used by gates does not
retain that information.

\begin{table*}[t]
\centering\small
\begin{tabular}{lrrrr|rrrrr}
\toprule
 & \multicolumn{4}{c|}{Moved answers vs.\ closed-book} & \multicolumn{5}{c}{Verifier on moved answers} \\
Arm & moved & help & hurt & both & \multicolumn{2}{c}{accept: right / wrong} & \multicolumn{3}{c}{reject: fix / harm / neutral} \\
\midrule
Source & 111 & 77 & 16 & 18 & 65 & 9 & 13 & 12 & 12 \\
No abstract & 117 & 22 & 74 & 21 & 2 & 5 & 71 & 20 & 19 \\
Diff.-label study & 114 & 19 & 69 & 26 & 1 & 1 & 68 & 18 & 26 \\
\bottomrule
\end{tabular}

\caption{What moved answers did, by arm (confirmatory sample). \emph{Help}:
closed-book wrong, naive right. \emph{Hurt}: the reverse. \emph{Both}: both wrong.
Right: the verifier's verdict on the moved answers. A rejection reverts to
closed-book and is a \emph{fix} if that is right and the naive answer was wrong,
a \emph{harm} in the reverse case, and \emph{neutral} if both are wrong.}
\label{tab:anatomy}
\end{table*}

\paragraph{Is the different-label study a conflict?} If it argued against the
answer, moves should land on its label. In \AnatSwapToLabel{} of
\AnatSwapMoved{} moves they did (\AnatSwapToLabelRate\%), and across all
questions the naive answer matched the neighbour's label (\AnatSwapNaiveEqLabel\%)
about as often as the closed-book answer did (\AnatSwapCbEqLabel\%; McNemar
$p{=}\AnatSwapTowardP$). On every measure we have (movement, direction, accuracy)
the arm behaves like the none arm, as plausible but irrelevant evidence.

\subsection{Support verification by arm}
\label{sec:res-support}
The verifier accepted the naive answer on \ConfAccG{} of source-arm questions,
\ConfAccN{} of none-arm questions, and \ConfAccS{} of different-label questions.
Source vs.\ different-label is H3 (\ConfPAcceptGoldVsSwap; \ConfHolmHThree).
Restricted to answers that moved, acceptance was \ConfAccMovG{}, \ConfAccMovN{},
and \ConfAccMovS{}. The different-label arm also contains an abstract, yet its
answers were accepted no more often than in the none arm (\ConfPAcceptNoneVsSwap).

Within the source arm, the verifier accepted \AnatTrGoldAccIfCorrect\% of correct
moved answers and \AnatTrGoldAccIfWrong\% of wrong ones (Table~\ref{tab:anatomy},
right). Of the source-arm moves it rejected,
\AnatTrGoldRejectedFix{} were fixes and \AnatTrGoldRejectedHarm{} were harms, so
there its net effect is nil. In the other arms rejections fixed
\AnatTrNoneRejectedFix{} and \AnatTrSwapRejectedFix{} answers against
\AnatTrNoneRejectedHarm{} and \AnatTrSwapRejectedHarm{} harms. These are verdicts
of one model checked against benchmark labels (see the limitations after
Section~\ref{sec:conclusion}).

\paragraph{A post-hoc support audit.} One author labelled \AudN{} confirmatory
cells, stratified by arm, verdict and correctness (Table~\ref{tab:audit}). For
each, they saw the question, the naive answer and the passage the verifier cited
(or, if it rejected, the source-slot abstract or top textbook hit), blind to arm and
verdict, and rated whether the passage supports the answer. To save effort,
\AudPrefN{} items were pre-labelled by a model of a third family
(\texttt{gemini-4-argon}) for the annotator to approve or correct, and \AudScratchN{}
random items were labelled from scratch to check anchoring. The check failed:
the annotator kept the suggested support label on \AudPrefEstAgree\% of
pre-filled items but matched it on only \AudScratchEstAgree\% of blank ones
(direct vs.\ not: Cohen's $\kappa=\AudScratchStrictKappa$). On the blank items
the annotator agreed with the verifier on \AudScratchHumanVer{} of
\AudScratchN{} (\AudScratchSource{} were source-arm), the pre-labeller on
\AudScratchModelVer. The pre-filled labels therefore largely reflect a second
model. We do not report the audit as validation of the verifier, and give no
precision or recall: on this stratified, anchored sample they would measure
model--model agreement.

The audit shows three descriptive patterns, which come from one anchored
author-annotator and are not independent evidence. First, in the arms without the source, every rejected answer
(\AudNoneRejN{} none, \AudDifferentlabelRejN{} different-label) lacked direct
support in the shown passage. Second, supported answers were not always correct: in the source
arm, \AudGoldWrongDirect{} of \AudGoldWrongN{} wrong answers were rated directly
supported by the source abstract, and the annotator's own answer from the passage
matched the PubMedQA label on \AudOwnAgree\% of \AudOwnN{} source-arm items. A
source abstract often supports more than one of yes/no/maybe, and the verifier's
\AudSourceRejN{} source-arm rejections included \AudSourceRejDirect{} rated directly
supported, consistent with its nil net effect there. Within the source arm, the
verdict carries little information, and the separation between arms comes mostly
from whether the source is present. Third, when the verifier
accepted an answer in an arm without the source, the passage it cited usually
supported that answer (\AudNoneAccDirect{} of \AudNoneAccN{} none,
\AudDifferentlabelAccDirect{} of \AudDifferentlabelAccN{} different-label), though
it was almost never the question's own study.

\begin{table}[t]
\centering\small
\resizebox{\columnwidth}{!}{\begin{tabular}{llrrrrrr}
\toprule
Arm & Verifier & $n$ & Direct & Infer. & Insuff. & Contra. & Same study \\
\midrule
Source & accept & 30 & 24 & 4 & 1 & 1 & 26 \\
Source & reject & 30 & 19 & 8 & 1 & 2 & 30 \\
None & accept & 15 & 12 & 1 & 2 & 0 & 0 \\
None & reject & 15 & 0 & 2 & 13 & 0 & 0 \\
Different-label & accept & 15 & 10 & 2 & 3 & 0 & 1 \\
Different-label & reject & 15 & 0 & 0 & 15 & 0 & 0 \\
\bottomrule
\end{tabular}
}
\caption{Post-hoc support audit (one annotator, \AudPrefN{} of \AudN{} items
pre-labelled by a third-family model; see text for anchoring). Columns give the
annotator's rating of whether the shown passage supports the naive answer, and how
many passages came from the question's own study.}
\label{tab:audit}
\end{table}

\begin{table*}[t]
\centering\small
\resizebox{\textwidth}{!}{\begin{tabular}{lccccccc}
\toprule
Policy & Source abstract & No abstract & Different-label study & All & $\Delta$ vs naive [95\% CI] & $p$ & Cost \\
\midrule
gpt-4.1 closed-book & 0.577 & 0.577 & 0.577 & 0.577 & $+0.039$ [$-0.004$, $+0.081$] & 0.08 & 2\% \\
gpt-4.1 naive & 0.751 & 0.429 & 0.434 & 0.538 & -- & -- & 100\% \\
gpt-4o-mini naive & 0.729 & 0.460 & 0.460 & 0.550 & $+0.011$ [$-0.025$, $+0.047$] & 0.57 & 8\% \\
gpt-4o-mini flip & 0.734 & 0.480 & 0.497 & 0.570 & $+0.032$ [$-0.005$, $+0.070$] & 0.10 & 10\% \\
Cascade flip & 0.677 & 0.500 & 0.531 & 0.570 & $+0.031$ [$+0.001$, $+0.061$] & 0.05 & 19\% \\
\midrule
gpt-4o-mini flip + verifier & 0.729 & 0.551 & 0.546 & 0.609 & $+0.070$ [$+0.026$, $+0.116$] & 0.003 & 42\% \\
Cascade flip + verifier & 0.683 & 0.589 & 0.586 & 0.619 & $+0.081$ [$+0.043$, $+0.118$] & $<$0.001 & 52\% \\
Verify disagreements & 0.754 & 0.574 & 0.577 & 0.635 & $+0.097$ [$+0.062$, $+0.131$] & $<$0.001 & 199\% \\
Verify all (gpt-4.1 naive) & 0.754 & 0.574 & 0.577 & 0.635 & $+0.097$ [$+0.062$, $+0.131$] & $<$0.001 & 403\% \\
\midrule
\textit{Condition-aware reference} & 0.751 & 0.577 & 0.577 & 0.635 & $+0.097$ [$+0.064$, $+0.129$] & $<$0.001 & 100\% \\
\bottomrule
\end{tabular}
}
\caption{Accuracy by arm, the three-arm mean (``All''), and the difference from
\texttt{gpt-4.1} naive RAG with a question-clustered bootstrap CI and permutation
$p$ (confirmatory sample, $n{=}${}\ConfN). Only the H1 row (verify disagreements) is
a registered test. The others are descriptive. Cost is relative to
\texttt{gpt-4.1} naive RAG. The condition-aware reference uses naive RAG in the
source arm and closed-book otherwise. It needs to know the arm, so it is not a
deployable policy, and its cost entry is a placeholder.}
\label{tab:policies}
\end{table*}

\subsection{Verified policies}
\label{sec:res-policies}
On the three-arm mixture, naive RAG scored \ConfNaiveAcc{} and closed-book
\ConfCBAcc{}. Verifying disagreements (H1) scored \ConfVDisAcc{} (\ConfVDisVs;
\ConfHolmHOne) and beat closed-book by \AnatVdCbPooled{} \AnatVdCbPooledCI{}. Its
cost was \ConfVDisCost{} of naive RAG's, half of verify-all's (\ConfVAllCost{})
but twice naive. Because the fallback cannot change an answer that already agrees with
closed-book, verify-disagreements equals verify-all by construction, and the
saving is the share of answers that do not move.

With the source, verify-disagreements was close to
naive RAG (\AnatArmGoldVdNaive{} \AnatArmGoldVdNaiveCI) and kept its
\AnatArmGoldNaiveCb{} lead over closed-book. Without it, it was close to closed-book
(none: \AnatArmNoneVdCb{} \AnatArmNoneVdCbCI; different-label: \AnatArmSwapVdCb{}
\AnatArmSwapVdCbCI) and recovered what naive RAG lost. It matched the accuracy of
the condition-aware reference (\ConfRefAcc{}), which is told the arm. Its
improvement over naive RAG came from the none and different-label arms, where it
reverted answers affected by irrelevant evidence.

\begin{figure}[t]
\centering
\includegraphics[width=\columnwidth]{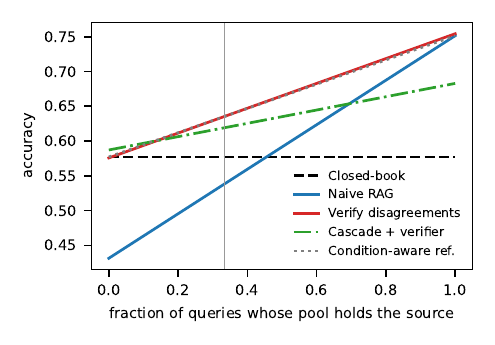}
\caption{Accuracy as the fraction of queries whose pool holds the source abstract
varies (the rest are split between the none and different-label arms), from
per-arm confirmatory accuracies. The vertical line is the experiment's $1/3$.}
\label{fig:prevalence}
\end{figure}

The pooled numbers therefore depend on how often the source is present.
Fig.~\ref{fig:prevalence} reweights the per-arm results, and naive RAG beats
closed-book only when more than \AnatBreakNaiveCb\% of pools hold the source.
Verify-disagreements is at or above closed-book at every prevalence (equal
at $0$, ahead by \AnatArmGoldVdCb{} at $1$) and never reliably below naive RAG, although its advantage over naive RAG shrinks to
zero as the source becomes always present. It is the better default only when one does not know how often retrieval finds
the right source. The registered three-arm
mixture is an experimental prior and need not match any deployment distribution.

Cheap gates without a verifier, the scout (\ConfMiniFlipAcc{}) and the cascade
(\ConfCascAcc{}), stayed close to naive (\ConfCascVs{} for the cascade). Adding
the verifier to the cascade scored \ConfCascVAcc{} at \ConfCascVCost{} of naive
cost, \ConfCascVvsVAll{} against verify-all, which makes it a cheaper operating
point that gives up a little accuracy.

\subsection{Triggers at equal budget}
\label{sec:res-trigger}
\begin{figure}[t]
\centering
\includegraphics[width=\columnwidth]{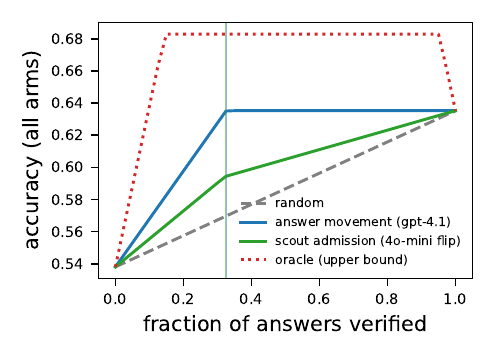}
\caption{Accuracy as a function of the fraction of answers sent to the verifier,
under four triggers (confirmatory sample). Vertical lines mark each trigger's
natural budget. The oracle verifies exactly the answers the verifier would fix.}
\label{fig:budget}
\end{figure}
A deployment may afford only some verifications. Fig.~\ref{fig:budget} ranks
answers by each trigger and verifies the top fraction. The answer model's own
movement fires on \ConfMovBudget{} of answers, and the scout on
\ConfScoutBudget{}. At the scout's budget, the movement trigger beat the scout
trigger (H2: \ConfHTwo; \ConfHolmHTwo). The registered test breaks ties among
equally ranked answers with one fixed random order. Over \AnatHTwoSeeds{} tie
orders the difference ranged from \AnatHTwoMin{} to \AnatHTwoMax{} (mean
\AnatHTwoMean), and every one gave $p\le\AnatHTwoPMax$, so H2 does not depend on
the seed. The gap is smaller than in the exploratory sample (\PreHTwo), as
expected after selection.

At the same budget, against random selection (over $200$ random draws), the
movement trigger gained \AnatMovementVsRandom{} \AnatMovementVsRandomCI{} and the
scout \AnatScoutVsRandom{} \AnatScoutVsRandomCI. The scout is better than random,
contrary to the exploratory sample, but recovers well under half of what the
answer model's own disagreement does. H2 compares two triggers from different
models, so it does not separate the kind of signal from the strength of the model
that produces it. The answer model's movement also marks exactly the answers the
fallback can change, so it reaches verify-all's accuracy at its natural budget.
The oracle, which verifies only answers the verifier would fix, reaches \ConfOracleMax:
the verifier also overturns some correct answers, so the remaining headroom
depends on the verifier itself. These trigger-budget costs count verification
calls only, and the movement trigger also needs the closed-book call, which every
fallback policy pays anyway.

\subsection{Post hoc: a synthetic conflict}
\label{sec:res-conflict}
Because the different-label study did not pull answers toward its conclusion,
we added two arms after the confirmatory analysis, on $200$ of the confirmatory
questions (Table~\ref{tab:e11}). In the \emph{counterfactual}
arm, \texttt{claude-sonnet-5.5} minimally edited the source abstract so that the
same study supports a different answer. A different-family check
(\texttt{gpt-4o-mini}, reading only the question and the edit) gave the target
answer for \ElvCfValidN{} (\ElvCfValid) of usable edits and the
original label for \ElvCfOrigAgree{} of unedited abstracts. In the
\emph{same-label} arm, the most similar other abstract with the \emph{same} label
replaced the source, controlling for a neighbouring study without a conflicting
conclusion.

The edited abstract acts as a conflict. \texttt{gpt-4.1}'s answer moved on
\ElvMovCfCI{} of questions, against \ElvMovNCI{} with no abstract
(\ElvPMovedCfVsN). Of these moves, \ElvDirCf{} landed on the counterfactual's
label, against \ElvDirCfPlacebo{} of no-abstract moves landing on that same
label. A paired test of moving onto that label at all, counterfactual against no
abstract, gave \ElvDirCfP. Naive accuracy
fell to \ElvNaiveAccCfCI. Restricted to validated edits, \ElvDirCfValid{} of moves
landed on the edit's label and naive accuracy was \ElvNaiveAccCfValidCI. The
same-label study moved answers about as often as no abstract: \ElvMovSameCI{} of
the \ElvNSame{} questions with complete runs (\ElvPMovedSameVsN), though naive accuracy
was higher (\ElvNaiveAccSameCI{} vs.\ \ElvNaiveAccN, \ElvPAccSameVsN). This is a provisional result, not a test of equivalence.

Support verification also fails in this arm. The
edited abstract belongs to the question's own study and states the wrong answer,
so Sonnet accepted \ElvAccSCfCI{} of naive answers in the counterfactual arm
(\ElvAccSCfValidCI{} on validated edits), against \ElvAccSNCI{} with no abstract.
Sonnet also wrote the edits, but the failure does not depend on that: with the
same prompt, \texttt{gpt-4.1} accepted \ElvAccGCfCI{} (\ElvAccGCfValidCI{} on
validated edits). On the \ElvVDisSN{} questions with every arm
available, verify-disagreements scored \ElvVDisSAccCf{} in that arm, above naive RAG (\ElvNaiveAccCf{}) but far below closed-book
(\ElvCBAccCf{}). The movement gate also fails here: it fires more often than in any
other arm, admitting the edited evidence. Our support measure only checks the answer against
the retrieved passage, a limitation the post-hoc audit (\S\ref{sec:res-support})
also points to.

Table~\ref{tab:e11} also reports two cheaper verifiers on the registered arms.
With \texttt{gpt-4.1} as its own verifier, acceptance was \ElvAccGGCI{} in the
source arm and \ElvAccGNCI{} and \ElvAccGSCI{} without it, against Sonnet's
\ElvAccSG{}, \ElvAccSN{} and \ElvAccSS{}. The same-family verifier is more lenient
everywhere, with a higher false-accept rate when the source is absent, and verify-disagreements with it
scored below Sonnet's on the \ElvVDisGN{} questions with both verifiers, over the
three registered arms and the counterfactual arm (\ElvSvsG). A single-pass baseline, in which \texttt{gpt-4.1}
answers and quotes in one call, produced a verbatim quote on \ElvQuoteOkGCI{} of
source-arm questions but also on \ElvQuoteOkNCI{} without the source. Quoting
alone separates the arms only weakly and passes about half of the answers that
lack the source, so the separate verification call produces the sharper split. In
accuracy, though, the single-pass baseline was within noise of Sonnet
verify-disagreements on the arms where both were collected (\ElvSvsQuote), at
about half its cost, so the case for the second call rests on acceptance
behaviour more than on accuracy.

\subsection{Textbook evidence (MedQA)}
\label{sec:res-boundary}
Quote-level support assumes that a passage can state the answer. Textbook
passages for MedQA vignettes rarely do: they supply facts from which the answer
follows. In the small exploratory MedQA runs (Table~\ref{tab:explore}, $n{=}150$),
Sonnet accepted \Ninesmed{} scout admissions, and adding it
moved \texttt{gpt-4o-mini} flip from $0.727$ to $0.700$, a difference of four
questions that is well within noise. Verify-all on \texttt{gpt-4.1} moved MedQA
accuracy from $0.853$ to $0.880$, also four questions and within noise. When no passage directly states the answer, the verifier often rejects the
evidence answer and returns the closed-book answer, which can help only if
closed-book is strong. The small sample supports this reading only as a hypothesis.
Weaker verifiers did not help: Haiku accepted \Ninehgold{} source-arm admissions
and \texttt{gpt-4.1} accepted \Ninefgold{} but also \Ninefngn{} none-arm ones.

\section{Related work}
\label{sec:related}

\paragraph{Adaptive retrieval.} Gates decide whether to retrieve from entity
popularity~\citep{whennottotrust}, question complexity~\citep{adaptiverag},
self-knowledge~\citep{skr}, low-confidence tokens~\citep{flare}, reflection
tokens~\citep{selfrag}, or a retrieval evaluator~\citep{crag}. Self-Route lets the
model declare the context insufficient~\citep{selfroute}. Counterfactual gating
decides after seeing whether the evidence moves the answer~\citep{mug}. We test
whether this signal separates supporting from irrelevant evidence.

\paragraph{Context sufficiency and knowledge conflict.} \citet{sufficient} ask
whether retrieved context is sufficient to answer, and find that models often
answer, and err, when it is not. Work on knowledge conflict shows that models
follow coherent counter-evidence~\citep{knowledgeconflict,longpre}. ClashEval
quantifies when models adopt wrong retrieved content over a correct
prior~\citep{clasheval}. Distractors degrade answers even when
irrelevant~\citep{distracted}. Our registered different-label arm, a real study about a
neighbouring question, turned out to act as an irrelevant distractor. A post-hoc arm with a minimally edited source abstract supplies a
synthetic conflict. We measure what each does to a gate and a verifier as well as
to a reader.

\paragraph{Attribution and verification.} Attribution
evaluation~\citep{ais}, citation generation~\citep{alce} and post-hoc
revision~\citep{rarr} ask whether output is supported by a source. Context
attribution~\citep{contextcite} and context-aware decoding~\citep{cad} measure or
amplify the context's influence on the output, the quantity a movement gate
uses. Our verifier is a strict, quote-constrained support test, and we evaluate
which answers should be sent to it and measure the resulting accuracy and cost.

\paragraph{Cascades.} FrugalGPT~\citep{frugalgpt} and AutoMix~\citep{automix}
escalate from cheap to expensive models on low confidence. Our scout plays the
same economic role for evidence admission. We find that the scout's influence
signal, from a weaker model, is a worse trigger than the answer model's own
(\S\ref{sec:res-trigger}).

\section{Conclusion}
\label{sec:conclusion}
Answer movement is a cheap, black-box measure of how much retrieved evidence
matters to a question. It is not a measure of whether the evidence is right. A
neighbouring study with a different conclusion moves answers about as often as the
source abstract (within about $8$ points), gates built on movement admit both, and the binary movement
signal discards the sign that distinguishes them. A quote-level support check
separates the arms, and falling back to the closed-book answer when support is
missing keeps naive RAG's accuracy where the source is present and closed-book's
where it is absent. The two signals compose: movement says which answers to check,
and support says which to keep. When the share of retrievals that find the right
source is unknown or modest, we recommend verifying disagreements, at about twice
naive RAG's cost. When it is
reliably high, naive RAG is as accurate and cheaper. Neither signal defends against a passage
that plausibly states a wrong answer.

\section*{Limitations}
\begin{itemize}
\item \textbf{What ``support'' means here.} The verifier's verdicts are one
model's judgments. The quote check guarantees only that the cited text exists in a
passage. It does not check entailment, and the prompt asks for the study's own
result, which the source abstract is constructed to contain. Our evidence that
the verifier measures support, and not recognition of the question's parent study,
is indirect: in the source arm it accepts correct moved answers far more often than wrong ones. We
attempted a human audit, but model pre-labelling anchored it and on the
\AudScratchN{} independently labelled items the annotator agreed with the verifier
only \AudScratchHumanVer{} times (\S\ref{sec:res-support}). Item-level validity of
the verifier is therefore unestablished, and an unassisted, multi-annotator expert
audit remains the most important missing piece.
\item \textbf{Conflicting evidence defeats both signals.} The registered
different-label arm turned out to supply irrelevant evidence without a conflict.
A post-hoc counterfactual arm, in which the source abstract was edited to support
another answer, pulled answers toward the edit, and the support verifier accepted
them (\S\ref{sec:res-conflict}). Neither movement nor quote-level support
protects against a passage that plausibly states a wrong answer. This needs
source credibility or cross-document checks that we do not study. The edits are
LLM-made and \ElvCfValid{} validated by a second model, and a verifier of
another family failed on them too.
\item \textbf{Mixture dependence.} The registered H1 effect is for a $1{:}1{:}1$
arm mixture. Per-arm results and Fig.~\ref{fig:prevalence} show how it changes,
but real retrieval prevalence is unknown.
\item \textbf{Scope.} One benchmark (PubMedQA, yes/no/maybe), one answer model and
scout pair, and one cross-family verifier that costs more per token than the
answer model. We have not separated the effect of verification from that of
consulting a second, stronger model. The MedQA boundary rests on a small
exploratory sample.
\item \textbf{Generalisation.} Temperature~0 with a single seed. Costs use list
prices that change. Proprietary models may be updated behind fixed identifiers.
We log exact model IDs and run dates.
\end{itemize}

\section*{Ethical considerations}
This work concerns medical question answering, but no system described here is
intended or validated for clinical use. Answers were scored against benchmark
labels and were not reviewed by clinicians. A verifier that rejects unsupported evidence reduces
one failure mode, following plausible but irrelevant studies, while leaving the
model's parametric errors in place. All data are public research benchmarks
(PubMedQA, MIT licence; MedQA; the MedRAG textbook corpus) and contain no patient
information. Models were accessed through commercial APIs under their terms of
use. AI assistants were used for coding, running experiments, and drafting and editing text, and the author reviewed all content and takes full responsibility for it.

\bibliography{refs_arxiv}

\appendix
\section{Pre-registered analysis plan}
\label{app:prereg}
The plan below was committed to the project repository on 14 November 2026 at
01:16 PST, while the E10 runs were in progress and before any confirmatory result
had been computed. We reproduce it in condensed form. The released repository has
the full text, unchanged, with the original commit hash and time.

\begin{itemize}
\item \textbf{Sample.} The first $500$ items of the seed-1 shuffle of PubMedQA's
labelled set. Items $1$--$150$ are exploratory (Appendix~\ref{app:explore}).
Items $151$--$500$ are confirmatory.
\item \textbf{Arms.} Source, none, and contrary, as in \S\ref{sec:design}.
\item \textbf{Models.} \texttt{gpt-4.1} answers, a \texttt{gpt-4o-mini} scout, and
a \texttt{claude-sonnet-5.5} verifier, with prompts unchanged from the
exploratory study.
\item \textbf{Primary hypotheses} (Holm, $\alpha{=}0.05$):
\begin{itemize}
\item \textbf{H1:} verify-disagreements beats \texttt{gpt-4.1} naive on the
three-arm mixture.
\item \textbf{H2:} at the scout's realised admission rate, the movement trigger
beats the scout trigger. Ties are broken by a fixed random order (seed~0).
\item \textbf{H3:} the verifier accepts naive answers more often in the source arm
than in the contrary arm (exact McNemar).
\end{itemize}
\item \textbf{Statistics.} H1 and H2 are question-clustered: the per-question mean
over arms, a percentile bootstrap CI, and a two-sided sign-flip permutation test.
\item \textbf{Descriptive analyses.} Per-arm movement and admission rates, all
policies by arm with costs, the full budget curves, and the same analyses on all
$500$ questions.
\end{itemize}
\paragraph{Deviations.} The registered tests were run as planned. API calls
rejected by the provider's rate limit were retried by the resumable runner, as
planned. After retries no question had a failed call, so all $350$ confirmatory
questions were analysed. Departures from the plan's reporting: (i) the first
draft omitted the registered all-$500$ descriptive tables, now in
Tables~\ref{tab:influence500}--\ref{tab:policies500}; (ii) the arm registered as
``contrary'' is reported as ``different-label study'' because the direction test
in \S\ref{sec:res-influence} showed it is not a demonstrated conflict;
(iii) every analysis in Table~\ref{tab:anatomy}, Fig.~\ref{fig:prevalence}, the
equivalence bounds, the tie-robustness check and the random-trigger intervals was
added after review and is post hoc, as is the support audit
(Table~\ref{tab:audit}), whose annotator is an author, and the counterfactual and
same-label arms (\S\ref{sec:res-conflict}, Table~\ref{tab:e11}), which reuse the
registered harness and prompts on questions $151$--$350$. We stopped E11
collection at a provider rate limit. Cells covering under $90\%$ of an arm are
reported as not collected, and the same-label arm has $132$ of $200$ questions. The exploratory appendix reports the original
two-arm runs. The different-label arm on questions $1$--$150$ was collected with the
confirmatory runs and appears only in the all-$500$ tables.

\begin{table*}[t]
\centering\small
\begin{tabular}{lccccc}
\toprule
& Source & No abstract & Swap (diff.\ label) & Counterfactual & Same label \\
\midrule
\multicolumn{6}{l}{\textit{Influence and support signals}} \\
gpt-4.1 answer moves & $34\%$ & $35\%$ & $33\%$ & $55\%$ & $27\%$ \\
4o-mini scout admits & $28\%$ & $32\%$ & $32\%$ & $44\%$ & $35\%$ \\
gpt-4.1 naive accuracy & $73\%$ & $44\%$ & $48\%$ & $12\%$ & $51\%$ \\
Sonnet accepts naive answer & $71\%$ & $8\%$ & $6\%$ & $70\%$ & $8\%$ \\
gpt-4.1 self-verifier accepts & $90\%$ & $16\%$ & $18\%$ & $90\%$ & -- \\
Single-pass quote verifies & $99\%$ & $52\%$ & $50\%$ & -- & -- \\
Moves landing on injected label & -- & -- & $27\%$ & $74\%$ & $22\%$ \\
\quad placebo (no abstract) & -- & -- & $27\%$ & $23\%$ & $14\%$ \\
\midrule
\multicolumn{6}{l}{\textit{Policy accuracy (cost vs.\ naive)}} \\
gpt-4.1 closed-book (2\%; $n{=}128$) & 0.578 & 0.578 & 0.578 & 0.578 & 0.578 \\
gpt-4.1 naive (100\%; $n{=}128$) & 0.711 & 0.438 & 0.477 & 0.102 & 0.508 \\
Verify-dis (Sonnet) (208\%; $n{=}128$) & 0.727 & 0.586 & 0.586 & 0.242 & 0.586 \\
Verify-dis (gpt-4.1 self) (144\%; $n{=}195$) & 0.728 & 0.549 & 0.549 & 0.164 & -- \\
Quote-and-answer (gpt-4.1) (107\%; $n{=}200$) & 0.755 & 0.540 & -- & -- & -- \\
\bottomrule
\end{tabular}

\caption{Post-hoc conflict arms (\S\ref{sec:res-conflict}) on $200$ confirmatory
questions (same-label: $132$, after collection stopped at a rate limit). Signal
rates use every question with data for that cell and are shown only if it covers
at least $90\%$ of the arm. A policy row includes an arm only if the policy's
inputs cover at least $95\%$ of it, and uses the questions common to its included
arms ($n$ per row), so a naive-accuracy signal cell and the naive policy row can
differ. Placebo: share of no-abstract moves that land on the same
injected label. ``--'': not collected or below threshold.}
\label{tab:e11}
\end{table*}

\begin{table}[h]
\centering\small
\resizebox{\columnwidth}{!}{\begin{tabular}{lccc}
\toprule
Signal & Source abstract & No abstract & Different-label study \\
\midrule
gpt-4.1 answer moves & 0.33 & 0.34 & 0.32 \\
4o-mini scout admits (flip) & 0.30 & 0.31 & 0.32 \\
4o-mini flip admits & 0.30 & 0.32 & 0.32 \\
Verifier accepts naive answer & 0.71 & 0.07 & 0.06 \\
\quad of moved answers & 0.64 & 0.05 & 0.01 \\
\quad of scout admissions & 0.79 & 0.05 & 0.04 \\
\bottomrule
\end{tabular}
}
\caption{Signals by arm on all $500$ questions (registered descriptive analysis).}
\label{tab:influence500}
\end{table}

\begin{table*}[h]
\centering\small
\resizebox{\textwidth}{!}{\begin{tabular}{lccccccc}
\toprule
Policy & Source abstract & No abstract & Different-label study & All & $\Delta$ vs naive [95\% CI] & $p$ & Cost \\
\midrule
gpt-4.1 closed-book & 0.584 & 0.584 & 0.584 & 0.584 & $+0.039$ [$+0.002$, $+0.076$] & 0.04 & 2\% \\
gpt-4.1 naive & 0.752 & 0.434 & 0.448 & 0.545 & -- & -- & 100\% \\
gpt-4o-mini naive & 0.736 & 0.464 & 0.460 & 0.553 & $+0.009$ [$-0.021$, $+0.039$] & 0.60 & 8\% \\
gpt-4o-mini flip & 0.752 & 0.486 & 0.486 & 0.575 & $+0.030$ [$-0.002$, $+0.061$] & 0.07 & 10\% \\
Cascade flip & 0.696 & 0.510 & 0.536 & 0.581 & $+0.036$ [$+0.009$, $+0.063$] & 0.009 & 19\% \\
\midrule
gpt-4o-mini flip + verifier & 0.740 & 0.562 & 0.560 & 0.621 & $+0.076$ [$+0.037$, $+0.114$] & $<$0.001 & 42\% \\
Cascade flip + verifier & 0.696 & 0.594 & 0.594 & 0.628 & $+0.083$ [$+0.051$, $+0.117$] & $<$0.001 & 51\% \\
Verify disagreements & 0.764 & 0.582 & 0.584 & 0.643 & $+0.099$ [$+0.068$, $+0.129$] & $<$0.001 & 200\% \\
Verify all (gpt-4.1 naive) & 0.764 & 0.582 & 0.584 & 0.643 & $+0.099$ [$+0.068$, $+0.129$] & $<$0.001 & 404\% \\
\midrule
\textit{Condition-aware reference} & 0.752 & 0.584 & 0.584 & 0.640 & $+0.095$ [$+0.067$, $+0.123$] & $<$0.001 & 100\% \\
\bottomrule
\end{tabular}
}
\caption{Policies on all $500$ questions (registered descriptive analysis;
questions $1$--$150$ informed the hypotheses, so these are not independent tests).}
\label{tab:policies500}
\end{table*}

\section{Prompts and settings}
\label{app:prompts}
All calls used temperature~$0$ through one provider, between 12 and 15 November
2026. The post-hoc arms (\S\ref{sec:res-conflict}) and the \texttt{gpt-4.1}
self-verifier ran on 14--15 November, after the confirmatory analysis was committed. Model identifiers: \texttt{gpt-4.1}, \texttt{gpt-4o-mini},
\texttt{claude-sonnet-5.5}. Passages are listed as ``[Doc $i$] text''. The answer
prompt is the pool, then: \emph{``Answer the multiple-choice question with ONLY
the letter of the best option. Output a single character and nothing else.''},
the question and the options \texttt{A.\ yes}, \texttt{B.\ no},
\texttt{C.\ maybe}. Closed-book omits the pool.

\paragraph{Verifier.} \emph{``You are an independent evidence auditor for a
medical QA system. Another model changed its answer after reading the references
below. Decide whether the references contain a specific statement (a finding,
result, number, or explicit fact) that DIRECTLY establishes the proposed answer to
THIS question. Topical relevance, background, or general plausibility is NOT
enough; for a study question the reference must report the study's own
result.''} It is followed by the references, the question, the proposed answer,
and a request for JSON \texttt{\{supported, doc, quote\}}. A verdict counts as
support only if \texttt{supported} is true and the first $120$ characters of the
quote, after whitespace and case normalisation, occur in a pool passage.

\paragraph{Post-hoc baselines (E11).} The \texttt{gpt-4.1} self-verifier uses the
verifier prompt above unchanged. The single-pass baseline asks \texttt{gpt-4.1},
given the same pool, to answer and to ``justify your answer with ONE sentence
copied VERBATIM from the references above that directly supports it (a finding,
result, number or explicit fact, not background)'', or to return ``none''. The
answer is kept if the quote has at least four words and passes the same verbatim
check. Otherwise the policy falls back to closed-book. The counterfactual editor
(\texttt{claude-sonnet-5.5}, temperature $0$) is asked for a minimal edit of the
abstract that keeps population, intervention and design but supports the target
answer.

\paragraph{Scout gate.} The cascade's scout (\texttt{gpt-4o-mini}) answers with
and without the pool. If its answer moves, \texttt{gpt-4.1} answers with the pool,
otherwise closed-book. The marginal-utility filter prompt is in the released code.

\section{Exploratory study}
\label{app:explore}
The exploratory study used questions $1$--$150$ in the source and none arms, plus
the MedQA and PubMedQA runs of a prior serving evaluation~\citep{mugserve}, in which only the source
condition exists. Table~\ref{tab:explore} lists the verified policies on those
runs. We designed the verifier after seeing the unverified logs, and chose the
no-gate and disagreement controls after seeing the gated results. Everything in
this appendix is therefore post hoc.

On the exploratory sample, the scout admitted evidence in \PreScoutG{} of
source-arm questions and \PreScoutN{} of none-arm questions (\PrePScoutGoldVsNone).
Answer movement was \PreMovG{} and \PreMovN{} (\PrePMovedGoldVsNone). Sonnet
accepted \PreAccG{} and \PreAccN{} of naive answers (\PrePAcceptGoldVsNone).
Verifying disagreements scored \PreVDisAcc{} against \PreNaiveAcc{} for naive
(\PreVDisVs). At the scout's budget, the movement trigger beat the scout trigger
(\PreHTwo). These are the effects H1--H3 were registered to test.

\begin{table*}[t]
\centering\small
\resizebox{\textwidth}{!}{\begin{tabular}{lccccccccc}
\toprule
 & \multicolumn{4}{c}{E7 (gold in pool)} & \multicolumn{4}{c}{E8 (PubMedQA, same questions)} \\
\cmidrule(lr){2-5}\cmidrule(lr){6-9}
Policy & MedQA & PubMedQA & Mixed & \$/1k q & Gold & No gold & Mixed & Admit (g/ng) \\
\midrule
gpt-4.1 naive & 0.853 & 0.753 & 0.803 & \$6.63 & 0.753 & 0.480 & 0.617 & -- \\
\quad + Sonnet verifier (no gate) & 0.880 & 0.787 & 0.833 & \$27.99 & 0.787 & 0.593 & 0.690 & 69\% / 7\% \\
\quad + Sonnet verifier (disagreements only) & 0.880 & 0.787 & 0.833 & \$11.05 & 0.787 & 0.593 & 0.690 & 88\% / 69\% \\
4o-mini flip & 0.727 & 0.793 & 0.760 & \$0.63 & 0.793 & 0.500 & 0.647 & 29\% / 29\% \\
\quad + Sonnet verifier & 0.700 & 0.767 & 0.733 & \$2.10 & 0.767 & 0.587 & 0.677 & 21\% / 0\% \\
\quad + Haiku verifier & 0.687 & 0.713 & 0.700 & \$1.11 & 0.713 & 0.580 & 0.647 & 15\% / 1\% \\
\quad + gpt-4.1 verifier & 0.713 & 0.760 & 0.737 & \$0.98 & 0.760 & 0.580 & 0.670 & 23\% / 2\% \\
Cascade flip & 0.893 & 0.740 & 0.817 & \$1.14 & 0.740 & 0.553 & 0.647 & 27\% / 29\% \\
\quad + Sonnet verifier & 0.887 & 0.733 & 0.810 & \$2.56 & 0.733 & 0.593 & 0.663 & 21\% / 0\% \\
\midrule
\textit{Condition-aware reference (gpt-4.1)} & -- & -- & -- & -- & 0.753 & 0.593 & 0.673 & 100\% / 0\% \\
\bottomrule
\end{tabular}
}
\caption{Exploratory study: verified policies next to unverified ones. E7 has
the source abstract in every PubMedQA pool, and MedQA pools hold only textbook
passages. E8 is questions $1$--$150$ in the source and none arms. ``\$/1k q'' is
on the E7 mixed workload. ``Admit'' is the fraction of answers that used the
evidence.}
\label{tab:explore}
\end{table*}

\end{document}